\pdfoutput=1
\documentclass[letterpaper, 10 pt, journal, twoside]{IEEEtran}
\pdfpagewidth=\paperwidth
\pdfpageheight=\paperheight
\usepackage{amsmath,amssymb,amsfonts}
\usepackage{newtxtext,newtxmath}
\usepackage[pdftex]{graphicx}
\usepackage{stfloats,booktabs,array,balance,placeins}
\usepackage{algorithm,float}
\usepackage[noend]{algpseudocode}
\algrenewcommand\algorithmicrequire{\textbf{Input:}}
\algrenewcommand\algorithmicensure{\textbf{Output:}}
\usepackage{cite}
\usepackage{xcolor,url}
\usepackage[hidelinks,bookmarks=false]{hyperref}
\hypersetup{
  pdftitle={TGS-Planner: Trajectory-Guided Surface Mapping and Planning for Ground Robot Navigation in Multi-Level Environments},
  pdfauthor={Xin Li, Xinlian Deng, Xingxing Li, Xiao Sun, Yuxuan Zhou},
  pdfkeywords={Traversable surfaces, multi-level environments, global path planning, traversability assessment, ground mobile robots}
}
\graphicspath{{figures/}}
\DeclareMathOperator{\clip}{clip}
\newcommand{\capyes}{\textcolor{green!55!black}{\ensuremath{\boldsymbol{\checkmark}}}}
\newcommand{\capno}{\textcolor{red!80!black}{\ensuremath{\boldsymbol{\times}}}}
\newcommand{\caphead}[2]{\shortstack[c]{\textbf{#1}\\\textbf{#2}}}

\title{TGS-Planner: Trajectory-Guided Surface Mapping and Planning for Ground Robot Navigation in Multi-Level Environments}
\author{Xin~Li, Xinlian~Deng, Xingxing~Li, Xiao~Sun, and~Yuxuan~Zhou%
\thanks{This work was supported in part by the National Natural Science Foundation of China under Grant 42425401 and Grant 62603519, and in part by the National Key Research and Development Program of China under Grant 2023YFB3907100. (Corresponding author: Xiao Sun.)}%
\thanks{The authors are with the School of Geodesy and Geomatics, Wuhan University, Wuhan 430070, China (e-mail: xsun@whu.edu.cn).}%
}
\begin{document}
\bstctlcite{IEEEexample:BSTcontrol}
\maketitle
\begin{abstract}
Ground robots often perform tasks in multi-level buildings and on rough terrain. Sparse scans of stairs or turning landings can fragment traversable paths in the map. Moreover, simple height thresholds struggle to distinguish mapped steps from low obstacles and to detect unexpected gaps in the ground. We present \textbf{TGS-Planner}, a lightweight, trajectory-guided surface mapping and navigation framework for multi-level environments. Given a pre-built 3D point cloud map and its collection trajectory, TGS-Planner tracks traversable surfaces along the trajectory to separate overlapping floors, link stairs and ramps, and complete surfaces across small gaps. A boundary-aware global planner then searches the surface graph for continuous cross-level routes that maintain clearance from drop-offs. During navigation, a prior-live fusion module aligns live LiDAR scans with surfaces along the route. It retains mapped steps while isolating low obstacles and detecting missing ground support via ray crossings. Evaluations on public datasets, closed-loop simulations, and real-world quadruped experiments show reliable cross-level connectivity, safe navigation, and real-time~onboard~execution.
\end{abstract}
\section{Introduction}

Autonomous inspection and delivery in multi-story buildings and outdoor facilities require ground robots to traverse stairs, ramps, and narrow turning landings~\cite{borges2022,chung2023}. In a typical repeated-visit mission, such as patrolling a multi-story building with narrow turning stairwells, a robot reuses a prior 3D map from an initial pass~\cite{ebadi2024} to reconstruct traversable multi-level surfaces and plan safe routes online despite post-mapping changes. However, existing pipelines face two key challenges.

First, at the \emph{mapping stage}, incomplete observation disrupts multi-level surface continuity. Existing 3D terrain maps use elevation grids, layered height slices, meshes, and point graphs~\cite{fankhauser2018,miki2022,pct2025,tang2026,meshnav2021,zhang2025,gaitmesh2020,putn2022} to model complex geometry. However, sensor blind spots at narrow stairwells and turning landings still leave unobserved dropouts that fragment traversable paths. Simply interpolating across these gaps risks bridging stair voids or overlapping floors. To handle incomplete scans, probabilistic depth completion~\cite{tao2022} fills missing geometry, while self-supervised learning~\cite{wellhausen2019,schmid2022,seo2023} predicts local traversability scores. Yet neither approach explicitly bounds multi-level surfaces or preserves discrete step links.

\begin{figure}[t]
\centering\includegraphics[width=\columnwidth]{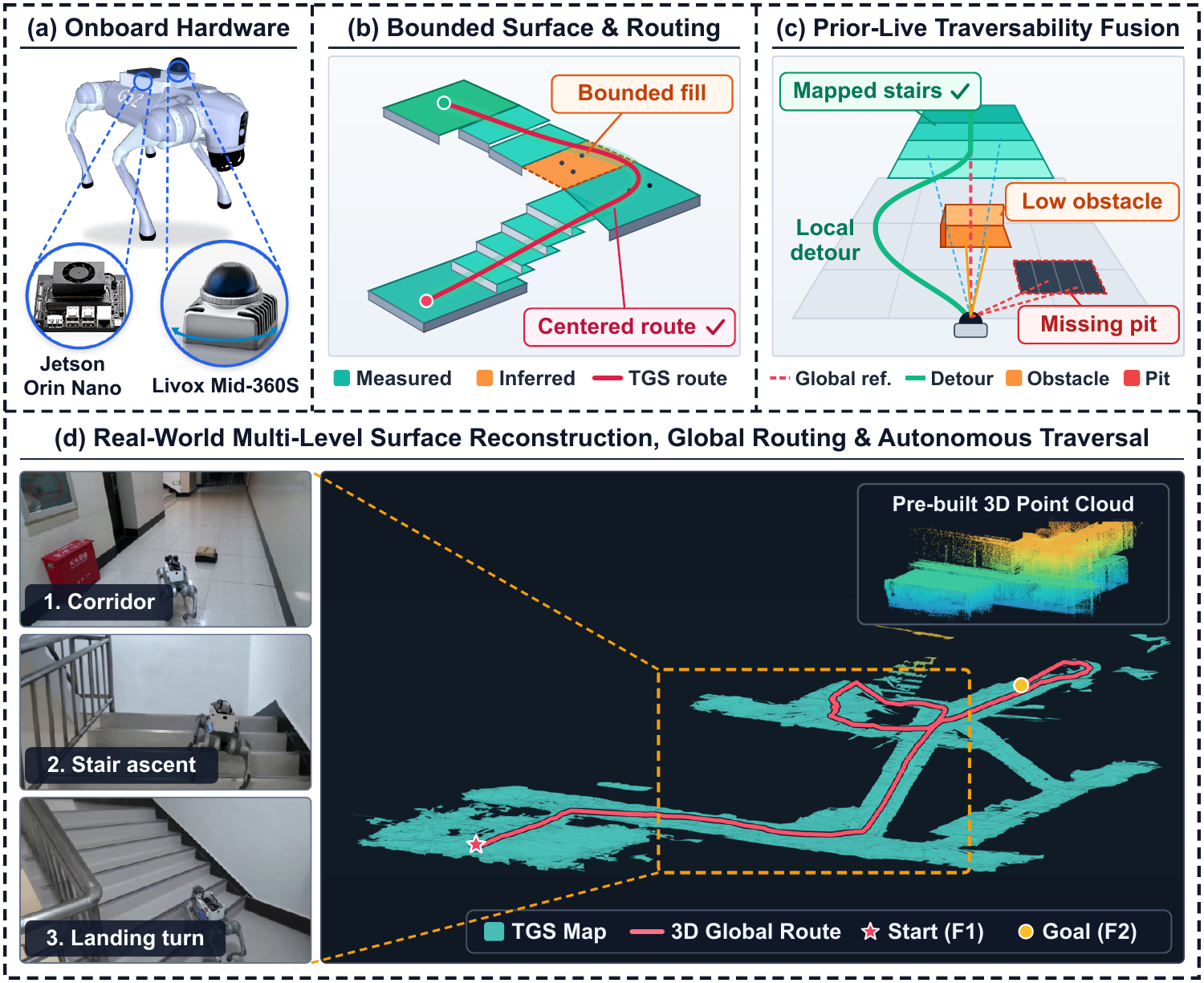}
\caption{Overview of TGS-Planner: (a)~quadruped platform and onboard hardware, (b)~bounded surface completion and boundary-aware routing, (c)~prior-live online fusion against low obstacles and pits, and (d)~real-world two-story reconstruction and autonomous traversal.}
\label{fig:sites}
\end{figure}

Second, at the \emph{planning and navigation stage}, routing safely across multi-level surfaces under post-mapping changes remains difficult. Globally, continuous mesh and shortest-path planners~\cite{meshnav2021,gaitmesh2020,retap2025,trg2025} struggle with discrete steps and often hug drop-off edges or cut unsupported corners. Such routes can cause wall contacts or local deadlocks. Locally, existing online replanners~\cite{far2022}, proprioceptive terrain estimators~\cite{pronav2024}, and local 3D occupancy planners~\cite{scan2026} operate without surface correspondence to the prior multi-level map. Consequently, local height thresholds confuse mapped stair risers with new low obstacles of comparable height, while unmapped negative obstacles (recessed pits or drop-offs) yield no above-ground returns and appear free in occupancy grids. Even when a prior map is queried directly, minor vertical or attitude drift rapidly corrupts naive height differencing.

\begin{table*}[!t]
\caption{Capability Comparison of Terrain Mapping and Navigation Methods}
\label{tab:comparison}
\centering
\footnotesize
\setlength{\tabcolsep}{4.5pt}
\renewcommand{\arraystretch}{0.90}
\begin{minipage}{0.94\textwidth}
\centering\begin{tabular*}{\linewidth}{@{\extracolsep{\fill}}lccccc@{}}
\toprule
\textbf{Methods} &
\caphead{Continuous}{surface queries} &
\caphead{Local gap}{completion} &
\caphead{Multi-level}{planning} &
\caphead{Missing-support}{detection} &
\caphead{Prior-live}{fusion} \\
\midrule
Elevation Mapping~\cite{miki2022} & \capyes & \capno  & \capno  & \capno  & \capno \\
GaitMesh~\cite{gaitmesh2020}      & \capyes & \capno  & \capyes & \capno  & \capno \\
MeshNav~\cite{meshnav2021}        & \capyes & \capno  & \capyes & \capno  & \capno \\
PCT-Planner~\cite{pct2025}        & \capno  & \capno  & \capyes & \capno  & \capno \\
Zhang \emph{et al.}~\cite{zhang2025} & \capyes & \capno & \capyes & \capno  & \capno \\
ReTAP~\cite{retap2025}            & \capno  & \capno  & \capyes & \capno  & \capno \\
Tang \emph{et al.}~\cite{tang2026} & \capno & \capno  & \capyes & \capno  & \capno \\
\textbf{TGS-Planner (Ours)}       & \capyes & \capyes & \capyes & \capyes & \capyes \\
\bottomrule
\end{tabular*}
\end{minipage}
\end{table*}

To address these challenges, we propose \textbf{TGS-Planner} (TGS, Fig.~\ref{fig:sites}), a trajectory-guided mapping and multi-level navigation framework. Our main contributions are threefold:

\begin{enumerate}
\item[\textbf{1)}] \textbf{Trajectory-guided multi-level surface mapping.} We select continuous surface heights along the trajectory via dynamic programming and refine open-riser stairs with upper tread fits. We also complete small blind-spot gaps using bounded trajectory cues and keep measured and inferred regions distinct (Sec.~\ref{sec:mapping}).
\item[\textbf{2)}] \textbf{Safe global planning on explicit surface graphs.} We construct a 3D graph connecting continuous surfaces and discrete step transfers with segment footprint checks. On this graph, a boundary proximity penalty centers routes away from drop-offs and walls to reduce corner contacts and deadlocks (Sec.~\ref{sec:global}).
\item[\textbf{3)}] \textbf{Online traversability fusion and local detouring.} We align live scans to the routed prior surface via 3-DoF drift alignment and check geometric consistency. This retains mapped treads and risers while isolating low obstacles and detecting missing support via multi-frame ray crossings (Sec.~\ref{sec:matching}).
\end{enumerate}

Fig.~\ref{fig:overview} illustrates the TGS-Planner pipeline. From a pre-built LiDAR map $P$ and trajectory $T$, it builds prior map $\mathcal{M}$, plans global route $\mathcal{P}$, and fuses live scans for safe local execution.

\section{Related Work}

\subsection{Multi-Level Terrain Representation and Completion}

3D terrain representations fall into grid or volumetric maps and explicit surface models (Table~\ref{tab:comparison}). Single-layer elevation maps~\cite{fankhauser2018,miki2022} cannot represent overlapping floors, while volumetric signed distance fields~\cite{oleynikova2017} reconstruct 3D free space without explicitly extracting walkable surfaces. Multi-layer slices in PCT-Planner (PCT)~\cite{pct2025} and weighted point graphs in Tang \emph{et al.}~\cite{tang2026} span multiple levels, yet their discrete representations lack continuous surfaces and stable inter-layer links. Explicit surface models include local planes in PUTN~\cite{putn2022}, triangular meshes in GaitMesh~\cite{gaitmesh2020} and MeshNav~\cite{meshnav2021}, and planar patches in Zhang \emph{et al.}~\cite{zhang2025}. They enable continuous height and boundary queries, yet still fragment where stair treads or turning landings are unobserved.

To handle incomplete scans, kernel inference~\cite{shan2018}, elevation inpainting~\cite{stolzle2022}, depth completion~\cite{tao2022}, and neural implicit mapping~\cite{zhong2023} densify geometry, while self-supervised methods~\cite{wellhausen2019,schmid2022,seo2023} predict local traversability scores. Their outputs are grids or local scores rather than bounded multi-level surfaces, so unconstrained interpolation risks bridging stair voids or merging overlapping floors. Reliable multi-level completion thus requires coupling geometric measurements with traversal trajectory evidence to separate overlapping levels and bound inferred regions.

\subsection{3D Navigation for Ground Robots}

Global planners for complex environments~\cite{wermelinger2016} typically decouple terrain evaluation from graph search: ReTAP~\cite{retap2025} evaluates OctoMap-NDT voxels, TRG-Planner~\cite{trg2025} builds a traversal risk graph over 2.5D elevation maps, and FAR Planner~\cite{far2022} updates visibility graphs online. However, these methods connect discrete nodes or voxels without verifying continuous surface support along search edges. On multi-level structures, sparse stairs easily fragment voxel maps, while unverified 3D edges cut across unsupported stairwell corners. Safe global planning therefore requires explicit step links, continuous edge support, and safe boundary clearance.

\begin{figure*}[!t]
\centering\includegraphics[width=0.98\textwidth]{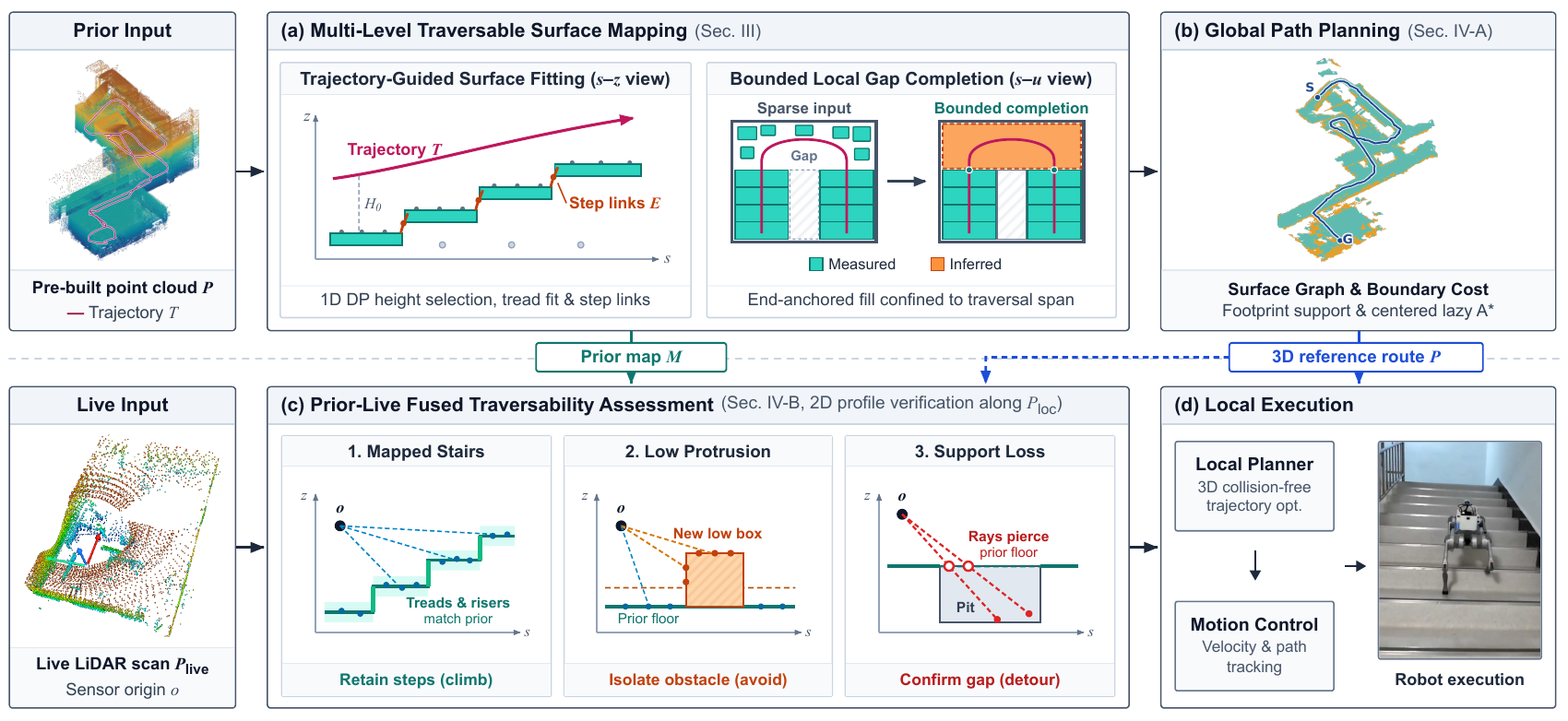}
\caption{System overview of TGS-Planner. Surface mapping~(a) builds prior map $\mathcal{M}$ for global planning~(b) of route $\mathcal{P}$; during navigation, prior-live fusion~(c) aligns live scans to retain mapped steps while avoiding obstacles and gaps for local execution~(d).}
\label{fig:overview}
\end{figure*}

Locally, perceptive locomotion~\cite{miki2022wild} and proprioceptive estimators~\cite{pronav2024} aid rough-terrain footholds, negative-obstacle detectors~\cite{larson2011} inspect scan dropouts for ditches, and local planners such as SCAN-Planner (SCAN)~\cite{scan2026} plan in a local 3D occupancy grid with fixed height thresholds. Without prior map correspondence, such grids treat all height jumps uniformly; they confuse mapped risers with low obstacles and miss unmapped pits. Vertical or pitch drift also corrupts raw prior differencing, requiring drift-tolerant prior-live fusion.

\section{Trajectory-Guided Multi-Level Surface Mapping}
\label{sec:mapping}

\subsection{Map Representation}
Given a pre-built 3D point cloud map $P=\{p_i\}_{i=1}^{N}$ and ordered sensor poses $T=\{\tau_j\}_{j=1}^{N_T}$ in a common coordinate frame, we represent the environment as a set of surface patches with explicit connections:
\begin{equation}\label{eq:map}
 \mathcal M=(V,\mathcal F,\mathcal E,\mathcal B,\Pi).
\end{equation}
$V$ and $\mathcal F$ denote surface nodes and patches, $\mathcal E$ stores admissible transfers, $\mathcal B$ stores patch traversability labels, and $\Pi$ distinguishes measured from inferred geometry. Horizontally overlapping surfaces retain independent heights, boundaries, and neighbors: continuous floors or ramps stitch along seams, whereas stair treads preserve jumps via step links.

\subsection{Trajectory-Guided Height Selection}
In a pre-built multi-level map $P$, overlapping floors, stair flights, and lower surfaces sit directly beneath the robot's path. To extract the single surface traversed by the robot, we first retain nearly horizontal points within a height band below the sensor, discarding ceilings and distant floors. Flat regions are fitted directly along the track. For sloped or stair traversals, we split $T$ into ordered segments $\mathcal S$ at sharp turns, lateral shifts, reversals, and interruptions, dividing curved flights into locally linear sub-segments. On each segment $\gamma\in\mathcal S$, the local heading defines longitudinal $s$ and lateral $u$ coordinates. We discretize $s$ at map resolution into longitudinal samples $\{s_k\}$ to collect corridor points across competing height layers.

At each observed sample $s_k$, corridor points cluster by height into candidate layers $C_{k,m}$ with median height $z_{k,m}$ and point count $n_{k,m}$. Blind-spot gaps split the observed samples along $\gamma$ into separate contiguous sequences, each indexed by $k=1,\dots,K$ (gaps are completed in Sec.~\ref{sec:gap}). On each sequence, we trace one continuous ground branch through the candidate layers via 1D dynamic programming (1D DP)~\cite{felzenszwalb2012} (Fig.~\ref{fig:completion}a), minimizing the accumulated cost $D_{k,m}$ of selecting layer $m$ at sample $k$:
\begin{equation}\label{eq:branch}
\begin{aligned}
D_{k,m}&=U_{k,m}+\min_{\ell\in A_{k,m}}
 \left[D_{k-1,\ell}+\lambda_t\frac{\Delta z_{\ell m}^{\,2}}{H_s^2+\Delta s_k^2}\right],\\
A_{k,m}&=\{\ell:\ |\Delta z_{\ell m}|\le H_s+\eta\Delta s_k\}.
\end{aligned}
\end{equation}
Here $\Delta z_{\ell m}=z_{k,m}-z_{k-1,\ell}$ is the height step from the previous sample, $\Delta s_k$ is sample spacing, $H_s$ is the maximum traversable step height, and $\eta$ accommodates steep stairs or ramps. The admissible set $A_{k,m}$ blocks cross-layer jumps, while $\lambda_t$ promotes smooth progression. At $k=1$, $D_{1,m}=U_{1,m}$ with unary cost
\begin{equation}\label{eq:unary}
U_{k,m}=-\lambda_n\log(1{+}n_{k,m})
 +\mathbf 1_{k=1}\lambda_0\!
 \left(\frac{z_{k,m}{-}z_T(s_1){+}H_0}{\sigma_0}\right)^2.
\end{equation}
The log-count term weighted by $\lambda_n$ favors dense treads while damping bias from nearby returns. Here $z_T(s)$ is the sensor elevation along $T$, while $\sigma_0$ and $\lambda_0$ set the prior scale and weight. Via indicator $\mathbf 1_{k=1}$, this prior anchors only $k=1$ near $z_T(s_1)-H_0$ to identify the starting level, leaving later samples unaffected by mounting offset or pitch bias. Backtracking optimal predecessors from the lowest-cost terminal layer in~\eqref{eq:branch} gives:
\begin{equation}\label{eq:backtrack}
 m_K^* = \arg\min_m D_{K,m},\qquad \mu_k = z_{k,m_k^*}\quad (k=1,\dots,K),
\end{equation}
which Sec.~\ref{sec:recon} smooths into continuous 3D surface patches.

\begin{algorithm}[!t]
\caption{Trajectory-Guided Multi-Level Surface Mapping}
\label{alg:surface}
\scriptsize\linespread{0.97}\selectfont
\begin{algorithmic}[1]
\Require Pre-built 3D point cloud map $P$, ordered trajectory $T$
\Ensure Multi-level surface map $\mathcal M=(V,\mathcal F,\mathcal E,\mathcal B,\Pi)$
\State $V \gets \varnothing,\;\mathcal F \gets \varnothing,\;\mathcal E \gets \varnothing,\;\mathcal B \gets \varnothing,\;\Pi \gets \varnothing$
\State $P_{\mathrm{cand}} \gets \mathrm{FilterBelowSensor}(P, T)$;\; $\mathcal S \gets \mathrm{SplitTrajectory}(T)$
\For{each segment $\gamma \in \mathcal S$}
  \State Sample $\{s_k\}$ in $(s,u)$; cluster $P_{\mathrm{cand}}$ into $\{(z_{k,m}, n_{k,m})\}$
  \For{each contiguous observed sequence $k = 1, \dots, K$}
    \State $D_{1,m} \gets U_{1,m}$ via~\eqref{eq:unary};\; update $D_{k,m}$ ($k=2,\dots,K$) via~\eqref{eq:branch}
    \State $\{\mu_k\} \gets \mathrm{Backtrack}(\arg\min_m D_{K,m})$ via~\eqref{eq:backtrack}
    \State Smooth $\{\mu_k\}$ via~\eqref{eq:smooth};\; fit $g_0(s)$, slope $a(s)$, and refined $g_1(s)$
    \State Build $(V_m, \mathcal F_m)$ via~\eqref{eq:surface};\; $\Pi(\mathcal F_m) \gets \text{measured}$
    \State $(V,\mathcal F) \gets (V \cup V_m,\; \mathcal F \cup \mathcal F_m)$
  \EndFor
  \For{each admissible gap $[s_L, s_R]$ with $|z_R - z_L| \le H_s + \eta(s_R - s_L)$}
    \State Build $(V_I, \mathcal F_I)$ via~\eqref{eq:completion}--\eqref{eq:relative};\; $\Pi(\mathcal F_I) \gets \text{inferred}$
    \State $(V,\mathcal F) \gets (V \cup V_I,\; \mathcal F \cup \mathcal F_I)$
  \EndFor
\EndFor
\State Stitch continuous boundaries in $(V, \mathcal F)$ and add seams to $\mathcal E$
\For{each remaining adjacent pair $(i, j)$ sharing a boundary}
  \If{$d_{ij}^{\mathrm{edge}} \le H_s$ via~\eqref{eq:step}}
    \State Add $(i, j)$ to $\mathcal E_{\mathrm{step}} \subseteq \mathcal E$
  \EndIf
\EndFor
\State Assign traversability labels $\mathcal B$ on $\mathcal F$ from residuals in $P$
\State \Return $\mathcal M=(V,\mathcal F,\mathcal E,\mathcal B,\Pi)$
\end{algorithmic}
\end{algorithm}

\subsection{Local Surface Reconstruction}
\label{sec:recon}
Given the backtracked heights $\{\mu_k\}$ from~\eqref{eq:branch}--\eqref{eq:backtrack}, we suppress quantization jitter without rounding step edges by solving a weighted penalized least-squares problem and clamping the smoothed estimate near $\mu_k$:
\begin{equation}\label{eq:smooth}
\begin{aligned}
\mathbf g^* &=\arg\min_{\mathbf g}\ \sum_k\big[
 (w_k+\epsilon)(g_k-\mu_k)^2+\lambda_g(\Delta^2g_k)^2\big],\\
g_k^{\mathrm{init}}&=\clip(g_k^*,\mu_k-\delta_g,\mu_k+\delta_g).
\end{aligned}
\end{equation}
Here $\Delta^2g_k=g_{k+1}-2g_k+g_{k-1}$ penalizes discrete curvature, $w_k$ is observation weight, $\lambda_g$ controls smoothness, a small regularizer $\epsilon>0$ ensures conditioning, and $\clip(x,a,b)=\min(\max(x,a),b)$ bounds the estimate within $\pm\delta_g$ of $\mu_k$. Piecewise cubic interpolation of $\{g_k^{\mathrm{init}}\}$ gives baseline $g_0(s)$, and a weighted lateral fit gives transverse slope $a(s)$.

\begin{figure}[!t]
\centering\includegraphics[width=0.99\columnwidth]{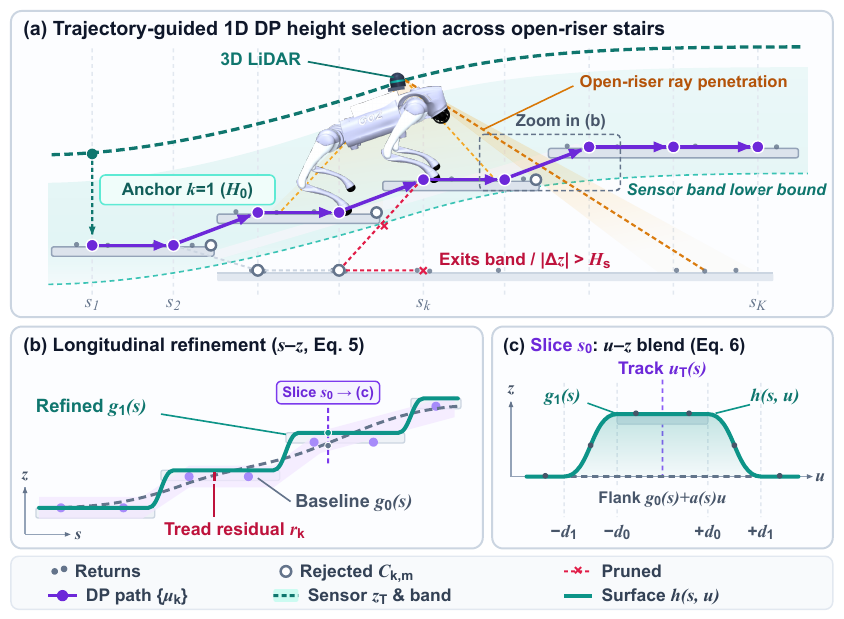}
\caption{Height selection and surface fit. (a)~1D DP selects continuous treads $\{\mu_k\}$ anchored at $k=1$ by $H_0$, pruning lower branches. (b)~Longitudinal ($s$--$z$) smoothing and residual $r_k$ refine $g_0$ into $g_1$. (c)~Transverse ($u$--$z$) slice at $s_0$ blends $g_1(s)$ along $u_T(s)$ into baseline $g_0(s)+a(s)u$.}
\label{fig:completion}
\end{figure}

On open-riser stairs with multiple candidate layers, returns beneath the treads can bias the median baseline $g_0(s)$ downward. We therefore add smoothed, bounded residuals $r_k$ toward the highest admissible local tread fit to obtain the refined profile $g_1(s)$ (Fig.~\ref{fig:completion}b). Because this lift applies only across the traversed stair width rather than flanking terrain, we blend $g_1(s)$ smoothly into the flanking baseline $g_0(s)+a(s)u$ using a cubic Hermite weight $\phi(d)$ of lateral distance $d=|u-u_T(s)|$ from trajectory offset $u_T(s)$. This gives the local surface height $h(s,u)$ without artificial side steps (Fig.~\ref{fig:completion}c):
\begin{equation}\label{eq:surface}
\begin{aligned}
h(s,u)&=g_0(s)+a(s)u+\phi(d)[g_1(s)-g_0(s)],\\
\phi(d)&=v^2(3-2v),\qquad
v=\clip\!\left(\frac{d_1-d}{d_1-d_0},0,1\right),
\end{aligned}
\end{equation}
which acts fully within inner lateral margin $d_0$ and vanishes smoothly beyond outer margin $d_1$. Surface nodes and patches are evaluated from~\eqref{eq:surface} strictly within the measured domain.

\subsection{Bounded Gap Completion and Level Connections}
\label{sec:gap}
At a stair-landing junction, occlusion can leave an unobserved strip between two measured boundaries (Fig.~\ref{fig:overview}a). Consider an interval $[s_L,s_R]$ crossed by one continuous traversal, with measured support heights $z_L,z_R$ at its ends. Completion requires an admissible span and $|z_R-z_L|\le H_s+\eta(s_R-s_L)$. With $t=(s-s_L)/(s_R-s_L)$ and end transverse slopes $a_L,a_R$, the inferred height inside the gap is
\begin{equation}\label{eq:completion}
h_I(s,u)=(1-t)z_L+t z_R+\mathcal I_s(\{\delta_j\})+u[(1-t)a_L+t a_R],
\end{equation}
where $\mathcal I_s$ linearly interpolates the trajectory's vertical deviations $\{\delta_j\}$ inside $[s_L,s_R]$, bounded within $\pm\delta_h$. For a pose at $s_j$ with $t_j=(s_j-s_L)/(s_R-s_L)$, its vertical deviation from the linear chord between $z_T(s_L)$ and $z_T(s_R)$ is
\begin{equation}\label{eq:relative}
\begin{aligned}
\delta_j^T&=z_T(s_j)-(1-t_j)z_T(s_L)-t_jz_T(s_R),\\
\delta_j&=\clip(\delta_j^T,-\delta_h,\delta_h).
\end{aligned}
\end{equation}
Because $H_0$ cancels in $\delta_j^T$, relative trajectory motion supplies a bounded shape cue while the measured ends fix elevation. Each inferred patch is logged in $\Pi$, confined to $[s_L,s_R]$, and never extrapolated across obstacles, edges, or other levels.

Finally, we stitch adjacent cells continuously if their height difference and corner spread along the shared edge lie within continuity tolerances without cross-layer overlap. In contrast, stair treads are linked via explicit step transfers. For adjacent pairs $(i,j)$ sharing a boundary, with heights $z_{i,1},z_{i,2}$ and $z_{j,1},z_{j,2}$ at the two endpoints of their shared edge,
\begin{equation}\label{eq:step}
 d_{ij}^{\mathrm{edge}}=
 \max\!\big(|z_{i,1}-z_{j,1}|,\ |z_{i,2}-z_{j,2}|\big).
\end{equation}
We add $(i,j)$ to $\mathcal E_{\mathrm{step}}\subseteq\mathcal E$ when $d_{ij}^{\mathrm{edge}}\le H_s$. Point-to-surface residuals from original returns then assign each patch's traversable or blocked label in $\mathcal B$, keeping $\mathcal M$ decoupled from robot body inflation (Algorithm~\ref{alg:surface}).

\section{Multi-Level Path Planning and Online Traversability Fusion}
\label{sec:planning}

\subsection{Boundary-Aware Multi-Level Global Path Planning}
\label{sec:global}
Let $\Omega_i$ and $h_i(x,y)$ denote the horizontal domain and height of traversable region $i$. We sample nodes across $\Omega_i$ and its boundaries at regular spacing, tagging each with surface height and region ID to keep stacked floors distinct. Within each region $\Omega_i$, edges connect neighboring nodes whose height difference is within tolerance. Across regions, edges along shared seams and step links in $\mathcal E_{\mathrm{step}}$ connect floors, ramps, and treads into a 3D graph $G=(V_G,\mathcal E_G)$ containing the start and goal poses. Because unconstrained shortest paths and shortcuts can cut across stairwell voids or hug walls and drop-offs, we verify support along each edge and add a boundary repulsion cost. Along a candidate straight edge $e=(v_a,v_b)$, let $q(t)=(1-t)v_a+t v_b$ ($t\in[0,1]$) be a 3D query point along $e$ with horizontal position $q_{xy}(t)$ and elevation $q_z(t)$. The parameter subset supported by region $i$ is
\begin{equation}\label{eq:support}
 I_i(e)=\{t{\in}[0,1]:q_{xy}(t){\in}\Omega_i,\,|q_z(t){-}h_i(q_{xy}(t))|{\le}\epsilon_s\},
\end{equation}
with height tolerance $\epsilon_s$. Edge $e$ is accepted only if the supported subsets $\{I_i(e)\}$ of connected regions cover $[0,1]$ ($\bigcup_i I_i(e)=[0,1]$) and the swept robot footprint stays supported with obstacle clearance on the same level. This excludes suspended gaps and cross-layer jumps.

For an accepted edge of length $L_e$, we evaluate the same-level Euclidean clearance $d_b(q)$ to drop-offs and blocked edges at $M_s$ samples $\{t_m\}_{m=1}^{M_s}\subset(0,1)$, and assign edge cost
\begin{equation}\label{eq:cost}
 c(e)=L_e\left[1+\frac{\lambda_b}{M_s}
 \sum_{m=1}^{M_s}\left(\max\!\left\{0,1-\frac{d_b(q(t_m))}{\rho_b}\right\}\right)^2\right],
\end{equation}
where $\rho_b$ and $\lambda_b$ set the repulsion range and weight. Beyond $\rho_b$, $c(e)=L_e$; on narrow stairs and landings,~\eqref{eq:cost} centers routes away from drop-offs and walls. Since $L_e\le c(e)$, lazy A$^\ast$ with an admissible Euclidean or reverse-geodesic heuristic finds an optimal path on $G$ while deferring support verification~\eqref{eq:support}, clearance checks, and cost evaluation~\eqref{eq:cost} until node expansion. We then apply cost-nonincreasing shortcutting to obtain the global route $\mathcal P$.

\subsection{Prior-Live Fused Online Traversability Assessment}
\label{sec:matching}
\begin{figure}[!t]
\centering\includegraphics[width=0.99\columnwidth]{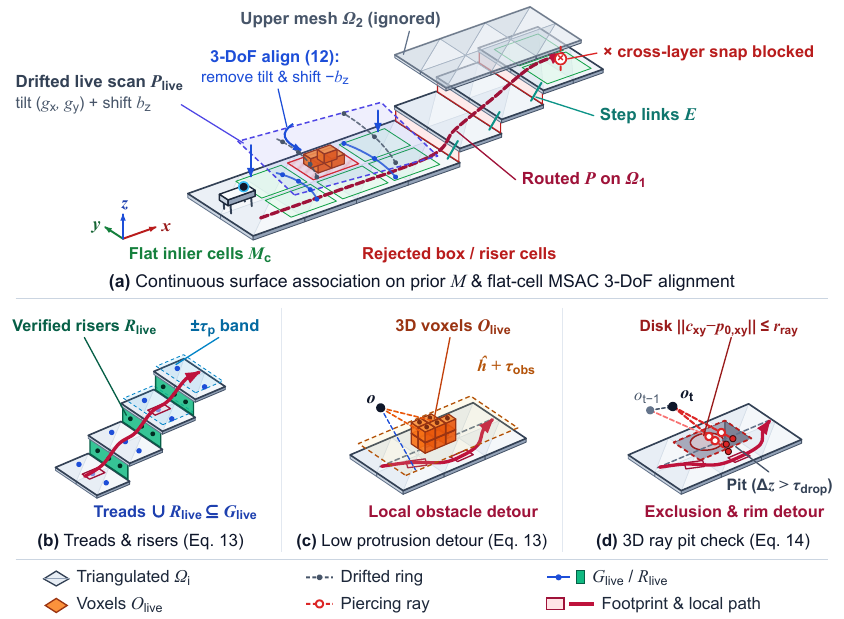}
\caption{Prior-live traversability fusion: (a)~route association and 3-DoF alignment~\eqref{eq:align}; (b)~mapped treads and verified risers $\mathcal R_{\mathrm{live}}$ enter $\mathcal G_{\mathrm{live}}$~\eqref{eq:match}; (c)~low protrusions exceed $\tau_{\mathrm{obs}}$ and enter $\mathcal O_{\mathrm{live}}$~\eqref{eq:match}; (d)~multi-frame 3D rays confirm support loss~\eqref{eq:raydrop}.}
\label{fig:matching}
\end{figure}

To distinguish mapped steps from low obstacles and detect unmapped pits under vertical or attitude odometry drift, we combine continuous surface association and local 3-DoF alignment with riser and 3D ray verification (Fig.~\ref{fig:matching}). First, we associate each non-flat waypoint of $\mathcal P$ with a continuous prior surface via forward-backward height tracking under a step-height limit, preventing waypoints on stacked flights from jumping across layers (Fig.~\ref{fig:matching}a). Within a local radius $r_{\mathrm{loc}}$ and lateral corridor around the robot position $(x_r,y_r)$, we query prior heights for points in $P_{\mathrm{live}}$ along the route, compute their elevation residuals, and bin them into XY cells. Retaining only flat cells with low height spread rejects risers, new obstacles, and pit rims. Each of the $M_c$ clean flat cells has relative centroid $(\Delta x_c,\Delta y_c)$ and mean residual $\bar e_c$. From these cells, we estimate the bounded 3-DoF drift $\theta=(b_z,g_x,g_y)^\top$ (vertical offset $b_z$ and tilt slopes $g_x,g_y$) via deterministic M-estimator Sample Consensus (MSAC):
\begin{equation}\label{eq:align}
 \theta^*=\operatorname*{arg\,max}_{\theta}\sum_{c=1}^{M_c}\max\!\left(0,\,1-\frac{r_c(\theta)^2}{\tau_{\mathrm{in}}^2}\right).
\end{equation}
Here $r_c(\theta)=\bar e_c-b_z-g_x\Delta x_c-g_y\Delta y_c$ is the planar residual and $\tau_{\mathrm{in}}$ is the inlier threshold. We then refine $\theta^*$ with regularized least squares on the inliers (falling back to vertical-only estimation of $b_z$ when planar support is degenerate) and apply exponential moving-average smoothing. Estimates below a deadband are ignored. Otherwise, we rotate $P_{\mathrm{live}}$ and origin $o$ via Rodrigues' formula and shift them by $-b_z$ into the prior frame for fusion (Fig.~\ref{fig:matching}a), then transform the result back to the odometry frame.

In the aligned frame, we find the nearest point $w^*=\arg\min_{w\in\mathcal P_{\mathrm{loc}}}\|p-w\|_2$ on the local route window $\mathcal P_{\mathrm{loc}}\subset\mathcal P$ for each $p=(x,y,z)\in P_{\mathrm{live}}$, and use its elevation $w_z^*$ to associate $p$ with prior patch $i^*(p)$ at height $h_p$. To separate local ground from low protrusions, we fit local ground planes $\hat{h}(x,y)$ over sliding $(s,u)$ route slices, accepting a plane only when it spans both sides of the route within width, slope, and residual bounds. Separately, to retain stair risers instead of flagging them as obstacles, we accept a steep vertical strip as a riser if it matches an explicit step link in $\mathcal E_{\mathrm{step}}$ or satisfies horizontal linearity, stair width, and prior-matched step spacing. Accepted strips form the verified riser set $\mathcal R_{\mathrm{live}}$ (Fig.~\ref{fig:matching}b). Together, these partition $P_{\mathrm{live}}$ into traversable returns $\mathcal G_{\mathrm{live}}$ and obstacles $\mathcal O_{\mathrm{live}}=P_{\mathrm{live}}\setminus\mathcal G_{\mathrm{live}}$:
\begin{equation}\label{eq:match}
\begin{gathered}
 h_p=h_{i^*(p)}(x,y),\quad i^*(p)=\operatorname*{arg\,min}_{\substack{i:\,(x,y)\in\Omega_i\\|h_i(x,y)-w_z^*|\le\tau_p}}\big|h_i(x,y)-w_z^*\big|,\\[2pt]
 \mathcal G_{\mathrm{live}}=\left\{\!\begin{array}{@{}l@{\;}l@{}}
  \{p{\in}P_b:z{<}\min(\hat h,h_p){+}\tau_{\mathrm{obs}}\}, & \text{flat},\\[2pt]
  \{p{\in}P_b:z{<}\hat h{+}\tau_{\mathrm{obs}}\ \text{or}\ |z{-}h_p|{<}\tau_{\mathrm{obs}}\}{\cup}\mathcal R_{\mathrm{live}}, & \text{non-flat},
 \end{array}\right.
\end{gathered}
\end{equation}
where $P_b=\{p\in P_{\mathrm{live}}:|z-h_p|\le\tau_p\}$, $\tau_p$ is the prior vertical matching tolerance, and $\tau_{\mathrm{obs}}$ is the obstacle protrusion threshold. Thus $\Omega_i$ and $P_b$ block cross-floor leakage, the flat branch isolates wide low obstacles ($z\ge h_p+\tau_{\mathrm{obs}}$) into $\mathcal O_{\mathrm{live}}$ (Fig.~\ref{fig:matching}c), and the non-flat branch keeps mapped treads (even when plane fitting fails) and risers $\mathcal R_{\mathrm{live}}$ (Fig.~\ref{fig:matching}b).

For post-mapping negative obstacles, we test 3D ray consistency against the prior (Fig.~\ref{fig:matching}d). Let $p_0=(p_{0,xy},z_0)$ be a prior surface point, $o=(o_{xy},o_z)$ the aligned sensor origin, and $p=(p_{xy},p_z)$ a live return. We set the drop threshold $\tau_{\mathrm{drop}}=\tau_{\mathrm{obs}}$ on flat segments and $H_s$ on stairs. When $o_z>z_0$ and $p_z<z_0-\tau_{\mathrm{drop}}$, the ray from $o$ to $p$ crosses elevation $z_0$ at fraction $\alpha$ and horizontal point $c_{xy}$, signaling support loss within lateral radius $r_{\mathrm{ray}}$:
\begin{equation}\label{eq:raydrop}
\begin{aligned}
 \alpha&=\frac{z_0-o_z}{p_z-o_z}\in(0,1),\\
 c_{xy}&=o_{xy}+\alpha(p_{xy}-o_{xy}),\qquad \|c_{xy}-p_{0,xy}\|_2\le r_{\mathrm{ray}}.
\end{aligned}
\end{equation}
Multi-frame voting confirms support loss only when rays pierce the routed prior surface, deeper hits lie off mapped lower layers, and returns near the pit rim persist across frames. This prevents false pits on rough terrain or open grates (\emph{SPX-2}). In the downstream local planner, only $\mathcal O_{\mathrm{live}}$ and confirmed exclusion cells are marked as occupied in the local grid, allowing the robot to detour around obstacles and pits while traversing $\mathcal G_{\mathrm{live}}$.

\section{Experimental Results}
\label{sec:experiments}

We evaluate TGS-Planner across six public datasets, four multi-level simulation layouts, and three real-world Unitree Go2 sites. Unless noted, all experiments use the same default parameters: $0.10$\,m surface resolution, step limit $H_s=0.22$\,m, repulsion range $\rho_b=0.60$\,m, fusion thresholds $\tau_p=0.16$\,m and $\tau_{\mathrm{obs}}=0.05$\,m, a $0.05$\,m SCAN local grid, and platform-specific nominal sensor height $H_0$.

\subsection{Multi-Level Map Connectivity on Public Datasets}
\label{sec:public-experiments}

\begin{figure*}[!b]
\centering\includegraphics[width=0.99\textwidth]{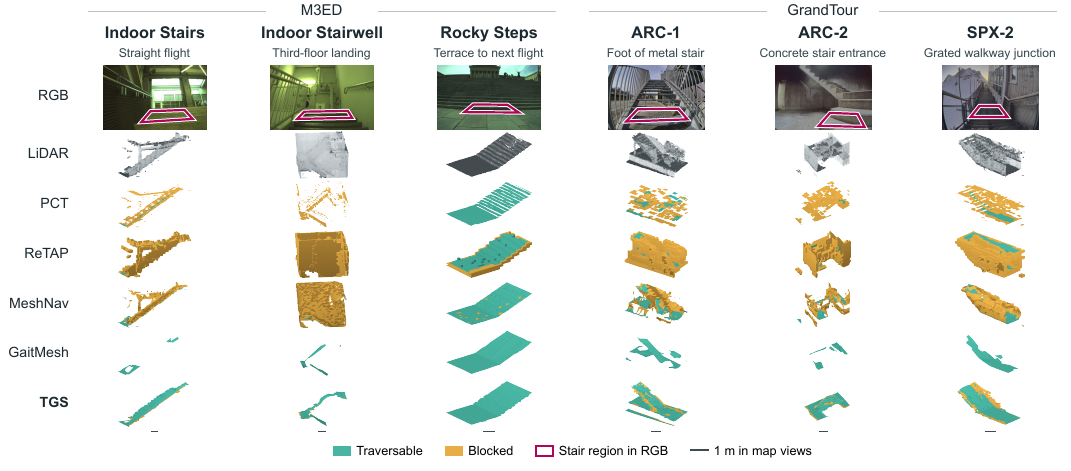}
\caption{Evaluated stair and landing regions in six public recordings. Each RGB outline marks the 3D region below; within each column, the LiDAR cloud and five maps (PCT, ReTAP, MeshNav, GaitMesh, TGS) share identical bounds, viewpoint, and scale.}
\label{fig:public-exp}
\end{figure*}

\textbf{Setup.} Fig.~\ref{fig:public-exp} benchmarks three M3ED~\cite{m3ed2023} sequences (\emph{Indoor Stairs}, \emph{Indoor Stairwell}, and \emph{Rocky Steps}) and three GrandTour~\cite{grandtour2026} sequences (\emph{ARC-1}, \emph{ARC-2}, and \emph{SPX-2}) on identical FAST-LIO2~\cite{fastlio2022} and DLIO~\cite{chen2023dlio} maps and trajectories. PCT~\cite{pct2025} uses its published quadruped configuration with $0.10$--$0.40$\,m slices, ReTAP~\cite{retap2025} runs OctoMap-NDT and 3D A$^\ast$ at its $0.20$\,m voxel resolution, and MeshNav~\cite{meshnav2021} and GaitMesh~\cite{gaitmesh2020} build $0.20$\,m ball-pivoting algorithm (BPA) meshes. We also ablate bounded gap completion (\emph{TGS w/o Compl.}) in Table~\ref{tab:public-exp}. Across 27 manually annotated stair and landing connections anchored to measured ground contacts, Table~\ref{tab:public-exp} reports verified connectivity $a/b$. A connection passes if a path along the measured stair corridor connects both endpoints within $0.30$\,m in XY and $0.25$\,m in Z.

\begin{table}[!t]
\centering
\caption{Cross-Level Stair/Ramp Route Connectivity (Verified / Total Start-to-Goal Queries) Across Six Public LiDAR Maps}
\label{tab:public-exp}
\scriptsize\renewcommand{\arraystretch}{0.93}
\setlength{\tabcolsep}{1.85pt}
\begin{tabular*}{\columnwidth}{@{\extracolsep{\fill}}lccccccc@{}}
\toprule
 & \multicolumn{3}{c}{\textbf{M3ED}} & \multicolumn{3}{c}{\textbf{GrandTour}} & \\
\cmidrule(lr){2-4}\cmidrule(lr){5-7}
\textbf{Method} & \textbf{Stairs} & \textbf{St.well} & \textbf{Rocky} & \textbf{ARC-1} & \textbf{ARC-2} & \textbf{SPX-2} & \textbf{Total} \\
\midrule
PCT-Planner~\cite{pct2025} & 0/4 & 0/6 & 4/6 & 0/3 & 0/5 & 0/3 & 4/27 \\
ReTAP~\cite{retap2025} & \textbf{4/4} & 0/6 & 1/6 & 1/3 & 0/5 & 0/3 & 6/27 \\
GaitMesh~\cite{gaitmesh2020} & 0/4 & 2/6 & 4/6 & 1/3 & 0/5 & 1/3 & 8/27 \\
MeshNav~\cite{meshnav2021} & \textbf{4/4} & 0/6 & \textbf{6/6} & 1/3 & 1/5 & 2/3 & 14/27 \\
\midrule
TGS w/o Compl. & \textbf{4/4} & 3/6 & \textbf{6/6} & \textbf{3/3} & \textbf{5/5} & \textbf{3/3} & 24/27 \\
\textbf{TGS-Planner (Ours)} & \textbf{4/4} & \textbf{6/6} & \textbf{6/6} & \textbf{3/3} & \textbf{5/5} & \textbf{3/3} & \textbf{27/27} \\
\bottomrule
\end{tabular*}
\end{table}

\textbf{Connectivity and Void Safety.} Table~\ref{tab:public-exp} shows that TGS verifies 27/27 cross-level connections, outperforming the four baselines (4/27--14/27). Sparse risers fragment ReTAP's voxel-NDT drivable set and leave holes in MeshNav and GaitMesh meshes (Fig.~\ref{fig:public-exp}), while PCT landing costs exceed its traversability threshold outside \emph{Rocky Steps}. In contrast, TGS uses trajectory-guided 1D DP to separate overlapping floors and open-riser stairs (e.g., \emph{ARC-1} and \emph{SPX-2}). It then connects discrete treads via explicit step links and bridges occluded turning landings with bounded completion. Disabling gap completion (\emph{TGS w/o Compl.}) loses half of \emph{Indoor Stairwell} (24/27 overall), confirming its role on blind-spot landings. No public step link exceeds $H_s$, and completion yields zero false bridges across 49 open-void queries.

\subsection{Closed-Loop Navigation in Simulation}
\label{sec:sim-experiments}

\begin{figure}[!t]
\centering\includegraphics[width=0.94\columnwidth]{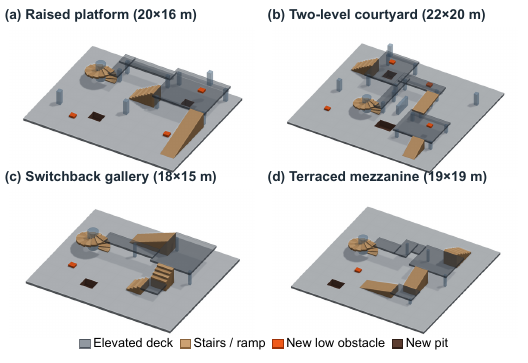}
\caption{Four multi-level simulation layouts: (a)~Layout~A (raised platform), (b)~Layout~B (courtyard), (c)~Layout~C (switchback gallery), and (d)~Layout~D (terraced mezzanine), with post-mapping low boxes (orange) and pits (brown).}
\label{fig:sim-layouts}
\end{figure}

\textbf{Setup and Metrics.} Fig.~\ref{fig:sim-layouts} shows four multi-level CoppeliaSim layouts~\cite{coppelia2013} with elevated decks. We evaluate 96 tasks, with 24 per layout evenly split among ramps, straight stairs, spiral stairs, multi-level transfers, low boxes, and pits. The low boxes and pits are added \emph{after} mapping. From identical prior maps, ReTAP runs OctoMap-NDT/3D A$^\ast$, PCT runs Tomogram/A$^\ast$/GPMP, and GaitMesh and MeshNav run Detour/CVP. Valid routes feed one shared SCAN~\cite{scan2026} local planner with a Go2 collision model. Across 480 closed-loop runs at $0.70$\,m/s, a run counts as a \emph{safe arrival} if the robot reaches within $0.10$\,m of the 3D goal without stalling or violating body, support, or pit clearance checks. Performance is scored by Success Rate (SR) and Success weighted by Path Length (SPL). SPL averages the ratio of shortest safe path length to distance traveled, capped at one. Failures score zero.

\begin{figure}[!t]
\centering\includegraphics[width=1.00\columnwidth]{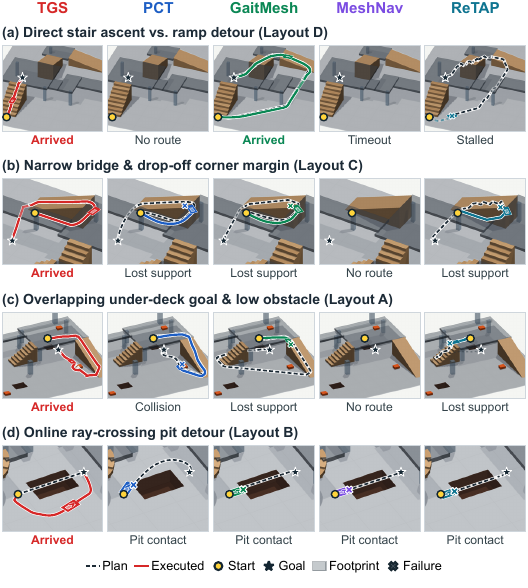}
\caption{Global plans (dashed) vs.\ executed paths (solid) across five methods: (a)~stair vs.\ ramp detour (D); (b)~bridge corner margin (C); (c)~under-deck goal and low box (A); (d)~pit detour (B).}
\label{fig:sim-exp}
\end{figure}

\textbf{Navigation Results.} Against simulation ground truth, TGS maps achieve 98.2\% surface support with $2.1$\,cm elevation mean absolute error (MAE). In Table~\ref{tab:nav-exp}, TGS with SCAN finds 96/96 routes and reaches 95/96 safe arrivals (99.0\% SR, 0.790 SPL) without collisions, support loss, or pit contacts, outperforming the four baselines (15.6\%--42.7\% SR). On static tasks, baselines often fail to route, stall, take lengthy ramp detours (Fig.~\ref{fig:sim-exp}a), or lose support at narrow bridge corners (Fig.~\ref{fig:sim-exp}b). In contrast, TGS climbs stairs directly via step links and stays centered away from drop-offs through boundary repulsion.%
\begin{table}[!t]
\centering
\caption{Closed-Loop Navigation Results Across Four Multi-Level Layouts (96 Tasks, 0.70\,m/s, Shared SCAN)}
\label{tab:nav-exp}
\scriptsize\renewcommand{\arraystretch}{0.96}
\setlength{\tabcolsep}{1.4pt}
\begin{tabular*}{\columnwidth}{@{\extracolsep{\fill}}lcccccc@{}}
\toprule
\textbf{System (+SCAN)} & \textbf{Glob.} & \textbf{Static (64)} & \textbf{Stat.\,SPL} & \textbf{Low/Pit (32)} & \textbf{SR} & \textbf{SPL} \\
\midrule
ReTAP~\cite{retap2025} & 88/96 & 12/64 & 0.184 & 3/16,\,0/16 & 15.6\% & 0.154 \\
MeshNav~\cite{meshnav2021} & 61/96 & 19/64 & 0.282 & 0/16,\,0/16 & 19.8\% & 0.188 \\
PCT-Planner~\cite{pct2025} & 58/96 & 24/64 & 0.269 & 0/16,\,0/16 & 25.0\% & 0.179 \\
GaitMesh~\cite{gaitmesh2020} & 94/96 & 41/64 & 0.479 & 0/16,\,0/16 & 42.7\% & 0.319 \\
\midrule
\textbf{TGS-Planner (Ours)} & \textbf{96/96} & \textbf{63/64} & \textbf{0.739} & \textbf{16/16},\,\textbf{16/16} & \textbf{99.0\%} & \textbf{0.790} \\
\bottomrule
\end{tabular*}
\end{table}
\ On post-mapping low boxes, default $0.10$\,m inflation in standard SCAN misses low protrusions (0/16--3/16 across baselines; Fig.~\ref{fig:sim-exp}c). Our prior-live fusion detours around all 16/16 low boxes without impairing stair traversal. On unmapped pits, all baselines suffer pit contacts (0/16; Fig.~\ref{fig:sim-exp}d) and prior-free negative-obstacle detectors~\cite{larson2011} conflate pits with stair descents or occlusions. In contrast, 3D ray verification clears all 16/16 pit tasks safely.

\begin{figure}[!t]
\centering\includegraphics[width=1.00\columnwidth]{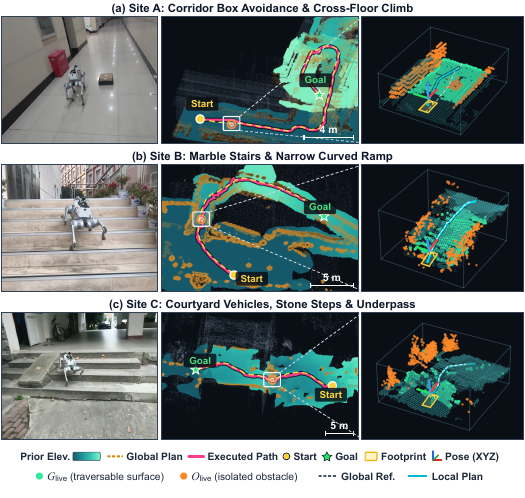}
\caption{Real-world navigation across Sites~A--C (left to right: field snapshot, prior route and executed path, onboard prior-live fusion $\mathcal G_{\mathrm{live}}/\mathcal O_{\mathrm{live}}$): (a)~Site~A box detour and stairwell climb; (b)~Site~B stairs and curved ramp; (c)~Site~C obstacles, steps, and underpass.}
\label{fig:field-exp}
\end{figure}

\textbf{Ablations.} We ablate the three core navigation modules in simulation. Without 3D ray verification, deep returns below the prior still catch most pits (15/16), but one run suffers a rim contact. Enabling ray verification detects support loss earlier and achieves 16/16 safe arrivals. Removing boundary repulsion reduces multi-level clearance by 60\% and induces corner stalls on narrow bridges. Under vertical and pitch odometry drift ($\pm 0.06$\,m $Z$ or $-1^\circ$ pitch), disabling 3-DoF alignment triggers frequent false obstacles and false pits, reducing closed-loop arrivals to 4/12 (33.3\% SR). Enabling alignment suppresses these false detections and restores 12/12 safe arrivals.

\subsection{Real-World Autonomous Navigation}
\label{sec:field-experiments}

\textbf{Deployment Setup.} We deploy TGS-Planner on a Unitree Go2 with a Livox Mid-360S and an 8\,GB Jetson Orin Nano, running FAST-LIO2~\cite{fastlio2022} and SCAN-Planner~\cite{scan2026} at speeds up to $0.70$\,m/s across three multi-level sites (Sites~A--C). A run counts as a \emph{safe arrival} when Go2 reaches within $0.15$\,m of the goal without collisions, falls, or intervention.

\textbf{Multi-Site Traversal and Online Fusion.} Across Sites~A--C (Fig.~\ref{fig:field-exp}), online fusion retains floor and stair treads in $\mathcal G_{\mathrm{live}}$ while isolating unmapped boxes, walls, flowerpots, dividers, and scooters in $\mathcal O_{\mathrm{live}}$. On Site~A (Fig.~\ref{fig:sites}d, Fig.~\ref{fig:field-exp}a), Go2 achieves 4/4 cross-floor arrivals and 5/5 post-mapping low-box trials, including a continuous $28.9$\,m detour and two-flight climb to Floor~2. On Site~B (Fig.~\ref{fig:field-exp}b), Go2 completes 6/6 safe arrivals across marble stairs and a curved ramp ($34.1$\,m climb). On the $63$\,m underpass Site~C (Fig.~\ref{fig:field-exp}c), Go2 completes 4/4 safe traversals ($72.3$\,m total), including climbing four stone steps under low ceiling clearance. Running purely on the Jetson Orin Nano CPU without GPU acceleration, our lightweight pipeline builds prior maps in $5.8$--$10.5$\,s, plans global routes in $44.9$\,ms (median), and completes online fusion within $13.6$\,ms per $10$\,Hz scan.

\section{Conclusion}
\label{sec:conclusion}

We presented TGS-Planner, a trajectory-guided surface mapping and navigation framework for repeated-visit multi-level environments. It combines explicit surface reconstruction and step links, boundary-aware global routing, and drift-corrected prior-live fusion for online traversal. Across six public datasets, TGS-Planner verifies 27/27 stair and landing connections compared to 4/27--14/27 for baselines. In 96 simulation trials, it achieves 95/96 safe arrivals (99.0\% SR vs.\ 15.6\%--42.7\% for baselines; 0.790 SPL), including 16/16 on both unmapped low boxes and pits. Real-world Unitree Go2 deployments confirm reliable real-time multi-level traversal across three sites on a Jetson Orin Nano CPU. In future work, we will extend gap completion beyond prior trajectories, test unmapped pits in field deployments, and fuse visual cues for non-reflective cavities. We have released TGS-Planner as open-source software at \mbox{\url{https://github.com/DXL-robotlab/TGS-Planner}}.

\IEEEtriggeratref{14}
\bibliographystyle{IEEEtran}
\bibliography{references}
\end{document}